\documentclass[10pt,twocolumn,letterpaper]{article}

\usepackage[pagenumbers]{cvpr} % To force page numbers, e.g. for an arXiv version

\newcommand{\shadow}[1]{}

\usepackage{adjustbox}
\usepackage{booktabs}
\usepackage{graphicx}
\usepackage{placeins}
\usepackage{multirow}
\definecolor{cvprblue}{rgb}{0.21,0.49,0.74}
\usepackage[pagebackref,breaklinks,colorlinks,allcolors=cvprblue]{hyperref}

\def\confName{CVPR}
\def\confYear{2027}

\title{CompActAD: Composition-Activated Nearest-Neighbor Matching for Language-Free Few-Shot Visual Anomaly Detection}

\author{
Thomas Lai$^{1,2}$ \qquad Narges Armanfard$^{1,2}$\\[0.5ex]
$^1$Department of Electrical and Computer Engineering, McGill University\\
$^2$Mila -- Quebec AI Institute\\
{\tt\small \{thomas.lai@mail., narges.armanfard@\}mcgill.ca}
}

\begin{document}
\maketitle
%%%%%%%%% SUBMISSION VERSION
% \input{sec/0_abstract}    
% \input{sec/1_intro}
% \input{sec/2_background}
% \input{sec/3_method}
% \input{sec/4_experiments}
% \input{sec/5_conclusion}
% \input{sec/6_LLM_usage}
%%%%%%%%% ARXIV VERSION
\begin{abstract}
Visual anomaly detection (AD) is critical in various industrial inspection and medical imaging applications. In few-shot AD (FSAD), the anomaly prediction of a query must be inferred from only a few normal reference images. Most existing methods either perform patch-level nearest-neighbor matching between the query and the references, or leverage an additional language prior via vision-language models or multimodal large language models (MLLMs). Although language-based models often require prompt design and extra text information, their semantic reasoning enables them to generalize beyond structural anomalies to logical anomalies, while language-free methods are less complex but are more specialized. We therefore propose CompActAD, which extends patch nearest neighbors to bag-of-visual-words to capture logical anomalies, supplementing its structural counterpart through a composition-activated gate. Without language or training, CompActAD achieves state-of-the-art generalist FSAD performance at two and four shots on AnomalyAgent's benchmark, with four-shot $79.83\,(+4.4\%)$ AUROC and $80.30\,(+0.7\%)$ F1-max over the agentic MLLM-based AnomalyAgent, averaged across industrial, medical, logical and logistics domains. Code will be made publicly available.
\end{abstract}    
\section{Introduction}
\label{sec:intro}

\begin{figure}
  \centering
  \includegraphics[width=0.9\linewidth,height=0.45\textheight,keepaspectratio]{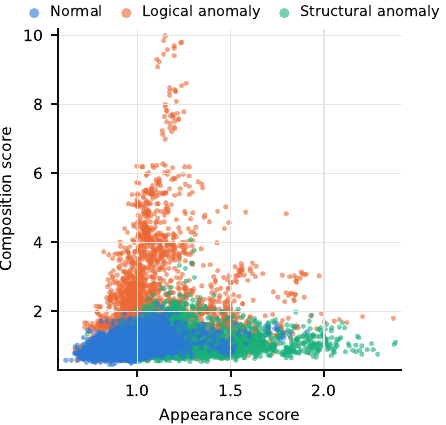}
  \caption{The MVTec LOCO dataset contains both logical and structural anomalies. Our proposed CompActAD assigns a composition score and an appearance score to each query. Logical anomalies rise along the composition score axis, while structural anomalies rise along the appearance score axis. Calibrated scores shown.}
  \label{fig:1}
\end{figure}

Visual anomaly detection (AD) is valuable in various domains, as anomalies can represent manufacturing defects in industrial processes~\cite{bergmann2019mvtec,zou2022spot} or lesions in medical diagnosis ~\cite{salehi2021multiresolution,li2019attention}. Additionally, visual anomalies can be structural, such as surface and textural defects, or logical, such as incorrect arrangements or object counts~\cite{bergmann2022beyond}.

As full-shot training-based methods achieve near-saturation performance on AD benchmarks, few-shot anomaly detection (FSAD) aims to detect anomalies with only a few normal reference images. In FSAD, language-based approaches~\cite{winclip,promptad,anomalyclip,kagprompt,adaptclip,univad,anomalygpt,logsad,anomalyagent} leverage additional text priors, vision-language alignment, prompt learning, semantic reasoning, or, more recently, agentic orchestration of multimodal large language models (MLLMs) to compensate for the limited knowledge of the normal distribution, resulting in good generalist performance in low-shot settings for both logical and structural anomalies across domains. Meanwhile, language- and training-free approaches~\cite{spade,patchcore,anomalydino,subspacead,hyperfsad,duoad} are typically based on patch nearest-neighbor matching, which can detect structural anomalies effectively without additional language priors or MLLMs. However, a known limitation of patch nearest-neighbor matching is its low performance on logical anomalies~\cite{anomalydino}, so its generalizability falls short of language-based methods.

In response, we propose \textbf{Comp}osition-\textbf{Act}ivated nearest-neighbor matching for \textbf{A}nomaly \textbf{D}etection (CompActAD), a language- and training-free few-shot anomaly detector, which assigns each query an appearance score and a composition score from the same patch tokens of a frozen backbone. The appearance score matches each patch to its nearest reference patch, while the composition score extends this idea to matching the image's counts of \emph{visual words} to those of its nearest reference. The two scores are complementary, as the appearance score detects structural anomalies, while the composition score provides additional evidence for logical anomalies that are missed by patch-level similarity. This is illustrated in \cref{fig:1}, where logical and structural anomalies separate along the composition and appearance score axes, respectively. Since visual-word counts also vary among normal images, a smooth composition-activated gate adds the composition score to the appearance score as it exceeds the normal variation observed in the references.

As a result, CompActAD bridges the gap between patch nearest-neighbor FSAD and logical anomaly detection, which in the few-shot setting was previously addressed with language priors and semantic reasoning. On AnomalyAgent's benchmark, which covers structural and logical anomalies in industrial, medical and logistics domains, CompActAD achieves state-of-the-art average AUROC and F1-max at two and four shots, surpassing the agentic, language-based AnomalyAgent and all other compared methods, including trained ones, without language or reasoning. On MVTec-AD and VisA, CompActAD remains competitive with specialized language-free methods, achieving the best MVTec-AD AUROC and VisA F1-max at four shots. Our contributions are as follows:

\begin{itemize}
    \item We propose CompActAD, which extends language-free patch nearest-neighbor matching to the composition of an image represented by bag-of-visual-words, capturing logical anomalies without segmentation models, language priors or training.
    \item We propose the composition-activated gate, which smoothly admits the composition score as it exceeds the normal variation of the references. It enables CompActAD to capture both structural and logical anomalies across industrial, medical and logistics domains under one unified setting.
    \item We demonstrate, without language or training, state-of-the-art average performance on AnomalyAgent's benchmark at two and four shots, improving four-shot AUROC by $+$4.4\% and F1-max by $+$0.7\% over the agentic, MLLM-based AnomalyAgent, while remaining competitive with specialized language-free methods on MVTec-AD and VisA.
\end{itemize}
\section{Related Work}
\label{sec:background}
\subsection{Few-shot anomaly detection}
In visual anomaly detection, the full-shot setting is where the full training set of the target domain is used to train the anomaly detector~\cite{zavrtanik2021draem,he2024diffusion,anomalymoe}. Performance on standard benchmarks such as MVTec-AD and VisA is near saturation in this setting. \shadow{It is not because of that... I meet with many industries, and there is a need for FSAD due to practical limitations in recording data.} Therefore, the field has shifted toward FSAD, where the anomaly detector only has access to a few reference images from the target domain. Most FSAD methods fall under two main branches: language-free reference-based approaches~\cite{spade,patchcore,anomalydino,subspacead,hyperfsad,duoad} or language model-based approaches~\cite{winclip,anomalyclip,univad,anomalyagent}. Some methods are also designed for zero-shot anomaly detection (ZSAD) \shadow{CITE our ZSAD paper}, where the anomaly decision relies on text-based priors or the pretraining prior of the model backbone instead of reference normals. Our work resides in the language-free reference-based few-shot setting \shadow{ensure all these terms are well defined before-- to me we can have a much stronger story in the intro on why we decided to focus on this sub-field}. 

\subsection{Language-free reference-based FSAD}
Most approaches in this branch belong to the patch nearest-neighbor family, with the earlier methods being SPADE~\cite{spade} and PatchCore~\cite{patchcore}; the latter was evaluated under the few-shot setting in~\cite{winclip}. Recent methods~\cite{anomalydino,subspacead,hyperfsad,duoad} are enabled by visual representation learning in vision transformer (ViT) backbones such as DINOv2~\cite{dinov2} and DINOv3~\cite{dinov3}. From the embeddings of these backbones, patch features are constructed, and a nearest-neighbor scoring operation between the query and the few-shot references defines the anomaly score. AnomalyDINO~\cite{anomalydino} uses cosine similarity and mean pooling across the top 1\% anomalous patches. SubspaceAD~\cite{subspacead} compares the query with the references in the PCA subspace of DINOv2-G's features via reconstruction residuals. Hyper-FSAD~\cite{hyperfsad} uses sparsemax to adaptively select support patches for each query patch, and additionally uses the backbone's global token. DuoAD~\cite{duoad} selects augmented views automatically and reweights patch scores by the attention of the global token.

Other trends in this branch include constructing a bank of rotated views of the reference normals~\cite{anomalydino,subspacead,duoad}, as many categories in structural industrial benchmarks are rotation-agnostic~\cite{subspacead}. Another recent trend is to utilize multiple layers of the frozen ViT backbone, as different depths may represent different levels of features, from surface and textural features to global, semantic features~\cite{subspacead,hyperfsad,duoad}. Specifically, SubspaceAD aggregates features before reference matching, while Hyper-FSAD and DuoAD aggregate the scores after reference matching at multiple layers.

While language-free methods are inexpensive and easy to deploy, they target surface-level structural anomalies, and their effectiveness on logical or other semantic anomalies is either limited~\cite{anomalydino} or absent from evaluation~\cite{subspacead,hyperfsad,duoad}. While our proposed method descends from this lineage, CompActAD addresses this gap by extending patch nearest-neighbor matching to the image composition.

\subsection{Language-based FSAD}
Language-based approaches supplement the few (or zero) reference normals with text priors via language alignment. Following the introduction of the CLIP VLM~\cite{clip}, WinCLIP~\cite{winclip} proposed prompt ensembles and window-based vision-language alignment for FSAD and ZSAD. Later work proposed prompts learned on target normals~\cite{promptad}, training on auxiliary data~\cite{anomalyclip}, learned graph prompts and adapters~\cite{kagprompt,adaptclip}, and component-level matching with language-grounded segmentation~\cite{univad}. Recently, MLLM-based and agentic approaches have been proposed~\cite{anomalyagent,anomalygpt,logsad}. AnomalyAgent~\cite{anomalyagent} introduced a training-free method based on agentic orchestration, tool use, a memory module, and multiple MLLMs. In addition to information from the language modality, the advantage of agentic FSAD methods includes reasoning capabilities that help capture logical and semantic anomalies. Conversely, since AnomalyAgent relies on GPT-5.1~\cite{gpt51} as its main MLLM and GPT-4.1-mini for auxiliary reasoning and memory modules, it is costly to run and difficult to deploy. In contrast, CompActAD captures logical anomalies without language or training (\cref{sec:method}).

\subsection{Logical anomaly detection}
Another related subfield is anomaly detection specialized in logical anomalies~\cite{psad,salad,logsad,logicad}. These methods begin with an image segmentation or object detection model to extract parts from an image, then reason over the extracted parts to detect logical anomalies. PSAD~\cite{psad} and SALAD~\cite{salad} are full-shot methods with trained segmentation models, scoring anomalies by class histograms or by a learned model of composition maps, respectively. LogSAD~\cite{logsad} and LogicAD~\cite{logicad} perform few-shot logical anomaly detection without training, using text-prompted segmentation or object detection, with MLLMs generating logic rules or describing the extracted parts.
\begin{figure*}[t]
  \centering
  \includegraphics[width=\linewidth]{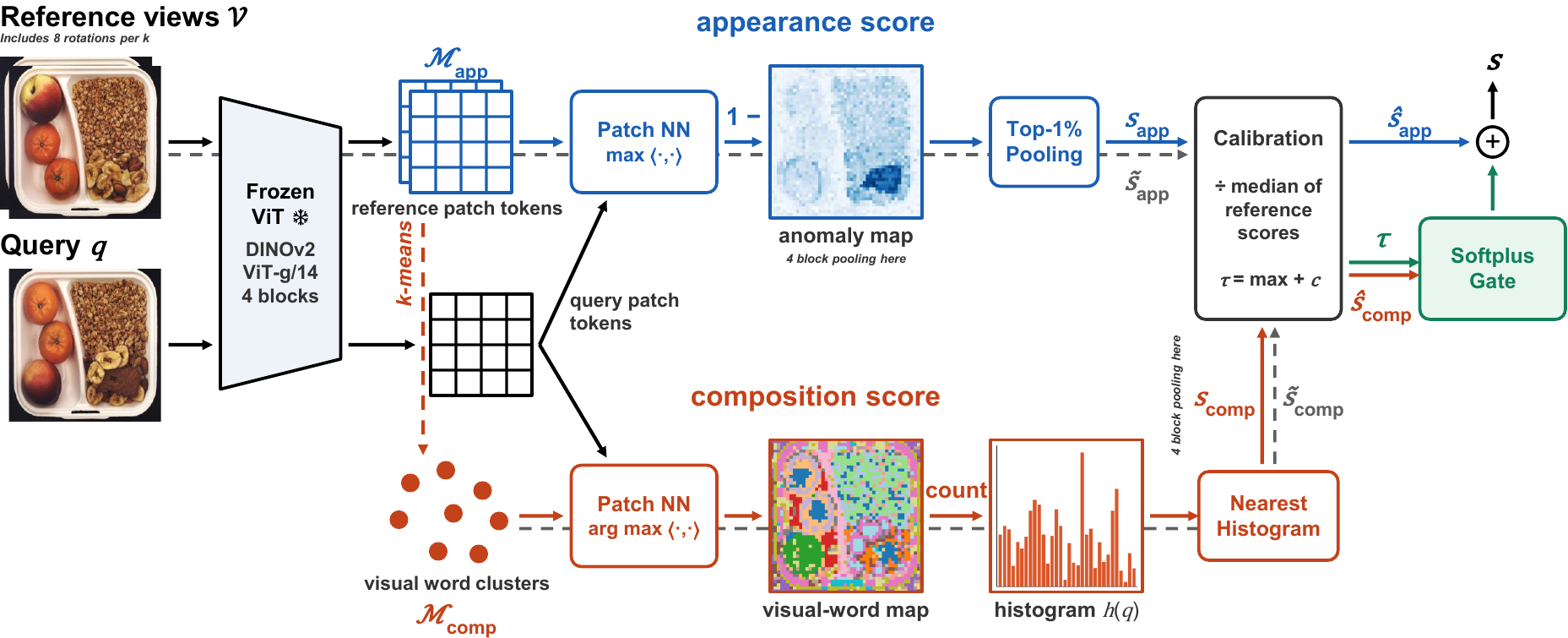}
  \caption{Overview of CompActAD. A frozen ViT encodes the query $q$ and the rotated reference views $\mathcal{V}$ into patch tokens, which are shared by both scores. \emph{Appearance score} (blue): each query patch is matched to its nearest reference patch (nearest neighbor, NN) in $\mathcal{M}_{\text{app}}$, and the resulting anomaly map is pooled over its top 1\% of patches. \emph{Composition score} (orange): each query patch is assigned to its nearest visual word in $\mathcal{M}_{\text{comp}}$ (k-means on the reference patch tokens), and the histogram of visual-word counts is compared with the nearest reference histogram. Both scores are calibrated by the reference scores (grey; each reference is scored against the other $k-1$ references). The appearance score enters the final score directly, whereas the Softplus gate (green) smoothly adds the composition score as it exceeds the threshold $\tau$. An example query from the breakfast box category of MVTec LOCO~\cite{bergmann2022beyond} is used for this illustration.}
  \label{fig:overview}
\end{figure*}

\section{Method}
\label{sec:method}

Building on the patch nearest-neighbor lineage, CompActAD consists of four steps (\cref{fig:overview}). A frozen backbone extracts patch tokens from the query and the rotated reference views (\cref{sec:feature_extraction}). Two nearest-neighbor operations on these shared tokens produce the appearance score and the composition score (\cref{sec:nn_matching}). The two scores are then calibrated on the references alone, and the composition-activated gate combines them into the final anomaly score (\cref{sec:gate}).

\subsection{Problem definition}
We define FSAD as follows: Given a query image $q$ and $k$ shots of reference normals $\mathcal{N}=\{n_1,n_2,\dots,n_k\}$, where $q$ and $n_i$ are assumed to be from the same domain, a few-shot anomaly detector $F$ predicts the anomaly score $s = F(q,\mathcal{N})\in[0,\infty)$, where a higher score means more anomalous. We call $F$ training-free if it uses no gradient-based optimization and no data beyond $\mathcal{N}$; any memory bank, including the visual words of \cref{sec:nn_matching}, is built from $\mathcal{N}$ at inference time.

\subsection{Feature extraction}\label{sec:feature_extraction}
For feature extraction, CompActAD uses the frozen DINOv2 ViT-g/14 (ViT-g)~\cite{dinov2} backbone to extract patch tokens. Input images are resized via bicubic resampling to the resolution of 672$\times$672 px followed by ImageNet normalization~\cite{deng2009imagenet}. Following recent findings~\cite{anomalydino,subspacead}, we rotate the $k$ reference normals by eight angles $\theta_r$, $r=1,\dots,8$, in $45^\circ$ steps (border reflected) to construct the reference views $\mathcal{V}=\{v_{i,r}\}$, which consist of $8k$ views, where $v_{i,1}=n_i$. We extract features from four intermediate transformer blocks $\ell \in \mathcal{L}$~\cite{subspacead,hyperfsad,duoad}, whose outputs are merged during scoring. After the frozen ViT-g pass, we extract the patch tokens from each selected block and apply DINOv2's final LayerNorm~\cite{dinov2} and L2-normalization. We denote the token of patch $j=1,\dots,P$ of an image $x$ at block $\ell$ as $p^{\ell}_{j}(x) \in \mathbb{R}^{D}$, where $P$ is the number of patches per image and $D$ is the token dimension.

\subsection{Nearest-neighbor matching}\label{sec:nn_matching}
For each block, the two parallel nearest-neighbor operations produce the appearance score, which mirrors general patch nearest-neighbor FSAD methods, and the composition score, which is adapted to capture logical anomalies. Both operations take the same patch tokens as input, and use those of the reference views to construct their respective memory banks $\mathcal{M}$. Then, both operations define a suitable similarity or distance measure to match each query patch with its nearest neighbor in $\mathcal{M}$ in order to compute an anomaly measure. The blocks merge after the nearest-neighbor step.

\subsubsection{Appearance score}
For each block, the memory bank for the appearance score consists of all patch tokens of the reference views, i.e., $\mathcal{M}^{\ell}_{\text{app}} = \{ p^{\ell}_{j'}(v) \mid v \in \mathcal{V},\, j'=1,\dots,P \}$, and each query patch is matched to its nearest neighbor in $\mathcal{M}^{\ell}_{\text{app}}$ by cosine similarity, i.e.,
\begin{equation}
  \operatorname{sim}^{\ell}_{j}(q) = \max_{v \in \mathcal{V},\, j'} \big\langle p^{\ell}_{j}(q),\, p^{\ell}_{j'}(v) \big\rangle .
  \label{eq:app_sim}
\end{equation}
To convert the similarity measure to an anomaly measure for each patch, we take $d^{\ell}_{j}(q) = 1 - \operatorname{sim}^{\ell}_{j}(q)$, which produces an anomaly map. Then, the anomaly maps of each block are aggregated by their patch-wise mean
\begin{equation}
  d_{j}(q) = \frac{1}{|\mathcal{L}|} \sum_{\ell \in \mathcal{L}} d^{\ell}_{j}(q) .
  \label{eq:app_blockmean}
\end{equation}
To determine the final appearance score $s_{\text{app}}$, we take the mean of the top 1$\%$ of the patches in $\{d_{j}(q)\}_{j=1}^{P}$, which corresponds to the 99th percentile tail value at risk~\cite{mcneil1999extreme,anomalydino}.

\subsubsection{Composition score}
To build the composition memory bank from the same patches that the appearance score uses, we treat the patches as visual tokens and compose a bag-of-visual-words~\cite{sivic2003video}. Specifically, for each block, we cluster all reference view patches (including rotated ones) by k-means with $K$ centroids $\mu^{\ell}_{1},\dots,\mu^{\ell}_{K}$, where each centroid represents a visual word, and the visual words form the composition memory bank $\mathcal{M}^{\ell}_{\text{comp}} = \{\mu^{\ell}_{1},\dots,\mu^{\ell}_{K}\}$. Then, each query patch is assigned the index $z^{\ell}_{j}(q)$ of its nearest neighbor in $\mathcal{M}^{\ell}_{\text{comp}}$, defined as the visual word with the largest dot-product, i.e.,
\begin{equation}
  z^{\ell}_{j}(x) = \operatorname*{arg\,max}_{m \in \{1,\dots,K\}} \big\langle p^{\ell}_{j}(x),\, \mu^{\ell}_{m} \big\rangle .
  \label{eq:comp_assign}
\end{equation}
Next, we construct a histogram $h^{\ell}(x) \in \mathbb{N}^{K}$ of visual-word counts for an image $x$, whose $m$-th entry $h^{\ell}_{m}(x)$ is the number of patches assigned to visual word $m$. We build both the query histogram $h^{\ell}(q)$ and the reference histograms $\mathcal{H}^{\ell} = \{ h^{\ell}(v) \mid v \in \mathcal{V} \}$ this way. To compare the query with the references, we take the minimum over the L2 standardized distances between the query histogram and the reference histograms in $\mathcal{H}^{\ell}$, i.e.,
\begin{equation}
  \delta^{\ell}(q) = \min_{v \in \mathcal{V}}
  \sqrt{\sum_{m=1}^{K} \left( \frac{h^{\ell}_{m}(q) - h^{\ell}_{m}(v)}{\sigma^{\ell}_{m} + 1} \right)^{2}} ,
  \label{eq:comp_dist}
\end{equation}
where $\delta^{\ell}(q)$ is the minimum distance, $\sigma^{\ell}_{m}$ is the standard deviation of $\{h^{\ell}_{m}(v)\}_{v \in \mathcal{V}}$, and the constant 1 dampens the effect of words with narrow spread and avoids zero-division. Finally, the composition score $s_{\text{comp}}$ is the mean minimum distance over the four blocks
\begin{equation}
  s_{\text{comp}} = \frac{1}{|\mathcal{L}|} \sum_{\ell \in \mathcal{L}} \delta^{\ell}(q) .
  \label{eq:comp_blockmean}
\end{equation}

\subsection{Composition-activated gate}\label{sec:gate}
Since the appearance score lies in $[0,2]$ and the composition score in $[0,\infty)$, we calibrate them using the reference normal views~\cite{psad}. First, we compute the normal appearance and composition scores $\tilde{s}_{\text{app},i}$ and $\tilde{s}_{\text{comp},i}$ of each unrotated view $v_{i,1}$, treating it as the query and using the views of the other $k-1$ references, $\mathcal{V}_{-i} = \{ v_{i',r} \mid i' \neq i \}$, in place of $\mathcal{V}$, including for fitting the visual words. Next, the query appearance and composition scores are divided by the median of their respective reference normal scores, giving $\hat{s}_{\text{app}}$ and $\hat{s}_{\text{comp}}$, i.e.,
\begin{equation}
  \hat{s}_{\text{app}} = \frac{s_{\text{app}}}{\operatorname{med}_{i}\, \tilde{s}_{\text{app},i}} ,
  \label{eq:calib}
\end{equation}
and likewise $\hat{s}_{\text{comp}}$. By taking the median of the reference normal scores, we can interpret $\hat{s}=1$ as the score of a typical normal sample, and $\hat{s}=2$ as twice the distance to a typical normal sample. Since the leave-one-out computation of $\tilde{s}_{\text{app},i}$ and $\tilde{s}_{\text{comp},i}$ requires $k>1$, at $k=1$, the denominator in \cref{eq:calib} is undefined, and thus CompActAD is defined as the appearance score only.

The reference-calibrated scores are then combined via the Softplus activation function~\cite{dugas2001incorporating}, which acts as a gate where the composition score is gradually activated as it passes a threshold defined with the maximum reference normal composition score, i.e.,
\begin{equation}
  s = \hat{s}_{\text{app}} + T \cdot \operatorname{softplus}\!\left( \frac{\hat{s}_{\text{comp}} - \tau}{T} \right) ,
  \label{eq:gate}
\end{equation}
where $\operatorname{softplus}(y) = \log(1 + e^{y})$, $T$ is the temperature that controls the smoothness of the hinge, and $\tau$ is the threshold
\begin{equation}
  \tau = \max_{i} \frac{\tilde{s}_{\text{comp},i}}{\operatorname{med}_{i'}\, \tilde{s}_{\text{comp},i'}} + c ,
  \label{eq:tau}
\end{equation}
where $c$ is a margin above the maximum reference normal composition score. We study the sensitivity of hyperparameters $T$, $c$, and $K$ in \cref{sec:sensitivity}.

Because visual-word counts also vary among normal images, the Softplus acts as a smooth hinge that progressively activates the composition score as it exceeds the normal variation observed among the references, which is expected when the query contains a logical anomaly. Conversely, the appearance score is ungated, as it measures local patch-level deviations and thus captures structural anomalies.
\section{Experiments}

\label{sec:experiments}

\begin{table*}
\caption{Comparison with few-shot anomaly detection baselines on AnomalyAgent's benchmark at $k\in\{2,4\}$, in AUROC and F1-max (\%). Baseline results are as printed in~\cite{anomalyagent};  CompActAD results are averaged over 12 shot draws (variation in Table~\ref{tab:s-h}), except on Kaputt, which provides only 3 fixed references, so its $k=4$ row uses $k=3$. Results at $k=1$, where CompActAD reduces to its appearance score, are in \cref{fig:2}. Within each $k$, best results are in \textbf{bold} and second best are \underline{underlined}. $^\dagger$trained on auxiliary data.}
  \label{tab:t1}
  \centering
  \footnotesize
  \setlength{\tabcolsep}{3.5pt}
  \begin{adjustbox}{max width=\linewidth}
  \begin{tabular}{@{}cl cc cc cc cc cc cc cc@{}}
    \toprule
    & & \multicolumn{2}{c}{PatchCore} & \multicolumn{2}{c}{WinCLIP+} & \multicolumn{2}{c}{Mem0} & \multicolumn{2}{c}{AprilGAN$^\dagger$} & \multicolumn{2}{c}{InCTRL$^\dagger$} & \multicolumn{2}{c}{AnomalyAgent} & \multicolumn{2}{c}{CompActAD (ours)} \\
    \cmidrule(lr){3-4} \cmidrule(lr){5-6} \cmidrule(lr){7-8} \cmidrule(lr){9-10} \cmidrule(lr){11-12} \cmidrule(lr){13-14} \cmidrule(l){15-16}
    $k$ & Dataset & AUROC & F1-max & AUROC & F1-max & AUROC & F1-max & AUROC & F1-max & AUROC & F1-max & AUROC & F1-max & AUROC & F1-max \\
    \midrule
    \multirow{6}{*}{$2$} & MVTec-AD & 86.8 & 88.4 & \underline{95.0} & 92.5 & 80.6 & 89.0 & 82.8 & 88.6 & 94.3 & \underline{92.9} & 85.6 & 91.2 & \textbf{98.01} & \textbf{97.50} \\
     & LOCO & 61.7 & 53.9 & 63.3 & 67.2 & 52.6 & 77.3 & 65.2 & 59.7 & 61.6 & 58.2 & \underline{66.3} & \underline{79.4} & \textbf{72.45} & \textbf{79.79} \\
     & LAG & 59.6 & 68.1 & 59.5 & 58.5 & 59.3 & 81.3 & \textbf{77.1} & 73.0 & 58.8 & 76.9 & 67.0 & \underline{82.3} & \underline{69.79} & \textbf{83.58} \\
     & HeadCT & 70.0 & 77.0 & 81.2 & 77.6 & 89.5 & 90.2 & 89.6 & 86.0 & \textbf{91.5} & \textbf{92.2} & \textbf{91.5} & \underline{91.6} & \underline{90.71} & 88.15 \\
     & Kaputt & 50.1 & 52.1 & 55.7 & 55.9 & 57.4 & 48.3 & 57.1 & \underline{56.5} & 57.7 & \textbf{56.9} & \textbf{63.0} & 51.5 & \underline{57.79} & 47.66 \\
    \cmidrule(l){2-16}
    & Average & 65.6 & 67.9 & 70.9 & 70.3 & 67.9 & 77.2 & 74.4 & 72.8 & 72.8 & 75.4 & \underline{74.7} & \underline{79.2} & \textbf{77.75} & \textbf{79.34} \\
    \midrule
    \multirow{6}{*}{$4$} & MVTec-AD & 89.7 & 89.5 & 94.9 & 93.0 & 82.4 & 89.2 & 82.7 & 88.9 & \underline{95.3} & \underline{93.8} & 86.4 & 91.8 & \textbf{98.69} & \textbf{97.91} \\
     & LOCO & 64.2 & 54.6 & 63.9 & 66.8 & 53.6 & 77.3 & 65.4 & 53.9 & 62.8 & 62.2 & \underline{67.4} & \underline{79.9} & \textbf{75.97} & \textbf{81.03} \\
     & LAG & 67.9 & 73.0 & 65.0 & 66.9 & 60.1 & 81.3 & \textbf{77.2} & 75.8 & \underline{72.4} & 80.8 & 68.8 & \underline{83.2} & 72.23 & \textbf{84.15} \\
     & HeadCT & 79.1 & \textbf{92.3} & 84.0 & 79.5 & 90.0 & 90.7 & 90.9 & \underline{92.1} & 91.8 & \textbf{92.3} & \underline{92.0} & 91.4 & \textbf{93.35} & 90.65 \\
     & Kaputt & 50.2 & 52.1 & 55.6 & \textbf{58.2} & 56.8 & 47.2 & 57.4 & \underline{57.7} & 57.3 & 57.1 & \textbf{62.7} & 51.8 & \underline{58.89} & 47.75 \\
    \cmidrule(l){2-16}
    & Average & 70.2 & 72.3 & 72.7 & 72.9 & 68.6 & 77.1 & 74.7 & 73.7 & \underline{75.9} & 77.2 & 75.5 & \underline{79.6} & \textbf{79.83} & \textbf{80.30} \\
    \bottomrule
  \end{tabular}
  \end{adjustbox}
\end{table*}

We evaluate CompActAD against few-shot methods, including language- and MLLM-based ones, on AnomalyAgent's benchmark, which covers industrial, logical, medical and logistics domains, to study its generalist FSAD performance. We also compare it with language-free methods on industrial benchmarks. Then, we show the contribution of the appearance score, composition score, and the composition-activated gate in an ablation study. Finally, we study the sensitivity of CompActAD to its hyperparameters, measure its computation cost, and analyze it qualitatively. Expanded results, including results with different backbones, are presented in Supplementary \cref{sec:supp_results}. Since the composition-activated gate is defined at the global level, CompActAD is evaluated on image-level FSAD only, although adapting it to pixel-level FSAD would be an interesting future study.

\subsection{Datasets}
For the main comparison, AnomalyAgent's benchmark ~\cite{anomalyagent} includes five datasets: the industrial MVTec-AD~\cite{bergmann2019mvtec}, logical MVTec LOCO AD (LOCO)~\cite{bergmann2022beyond}, medical HeadCT~\cite{salehi2021multiresolution} and Large-scale Attention-based Glaucoma (LAG)~\cite{li2019attention}, and logistics Kaputt~\cite{hofer2025kaputt} datasets. We further report CompActAD's performance on the industrial VisA~\cite{zou2022spot} dataset to enable comparison with language-free FSAD methods that typically report on the industrial MVTec-AD and VisA combination.

\subsection{Baselines}
In our general comparison, we compare CompActAD against the canonical FSAD method PatchCore~\cite{patchcore}, the canonical CLIP-based FSAD method WinCLIP+~\cite{winclip}, an adapted general agentic framework Mem0~\cite{mem0}, the FSAD-focused agentic framework AnomalyAgent~\cite{anomalyagent}, and two methods trained on auxiliary datasets, AprilGAN~\cite{aprilgan} and InCTRL~\cite{inctrl}. In our comparison against language-free FSAD methods, we compare CompActAD against SPADE~\cite{spade}, PatchCore~\cite{patchcore}, AnomalyDINO~\cite{anomalydino}, SubspaceAD~\cite{subspacead}, Hyper-FSAD~\cite{hyperfsad}, and DuoAD~\cite{duoad}. Baseline results are taken from their papers, with details in table captions. A comparison with other language-based FSAD methods PromptAD~\cite{promptad}, KAG-prompt~\cite{kagprompt}, AdaptCLIP~\cite{adaptclip}, and UniVAD~\cite{univad} on overlapping datasets is included in Supplementary \cref{sec:more_language_comp}.

\subsection{Evaluation metrics}
Following ~\cite{anomalyagent}, we evaluate CompActAD with the image-level area under the receiver operating characteristic curve (AUROC) and the maximum F1 score over all thresholds (F1-max). Following the language-free methods~\cite{anomalydino,hyperfsad,duoad}, we also report the average precision (AP). All metrics are computed per category before the average is taken for each dataset.

\subsection{Implementation details}
CompActAD uses the frozen DINOv2 ViT-g/14 backbone~\cite{dinov2} with 1.14B parameters. Input images are resized to $672 \times 672$ px, and output patches are $14 \times 14$ px, which gives $48 \times 48 = 2{,}304$ patch tokens per block. We extract patch tokens from blocks $\{4, 24, 30, 34\}$ (1-indexed, out of 40), which follows the layer choice of Hyper-FSAD~\cite{hyperfsadv1} mapped to the depth of ViT-g. The visual words are fitted with k-means, initialized with k-means++~\cite{arthur2007kmeanspp} and run for 15 Lloyd iterations~\cite{lloyd1982least}. Unless otherwise stated, all comparisons use the default hyperparameters $K=32$, $T=0.25$ and $c=1$. On every dataset except Kaputt, results are averaged over 12 random seeds, which set both the shot draw and the k-means initialization; on Kaputt, the three provided references and the k-means seed are fixed. CompActAD is implemented in Python with PyTorch, timm and NumPy, and all inference, including feature extraction and k-means, was run on NVIDIA RTX 5000 Ada Generation GPUs.

\subsection{Generalist FSAD performance}
We first evaluate CompActAD on AnomalyAgent's benchmark (\cref{tab:t1}). At $k=4$, CompActAD achieves state-of-the-art average AUROC (79.83\%) and F1-max (80.30\%) across the five industrial, logical, medical and logistics datasets, which is $+$4.4\% and $+$0.7\% above AnomalyAgent and above all other compared methods, including the trained AprilGAN and InCTRL, without MLLM reasoning or text priors. On individual datasets, it achieves the highest AUROC and F1-max on three of the five datasets each, with the largest margin on the logical anomaly benchmark LOCO, at $+$8.6\% AUROC above the next-best method, where the composition score also contributes most (\cref{tab:t5}). At $k=2$, CompActAD also leads the average AUROC (77.75\%) and F1-max (79.34\%), which are $+$3.1\% and $+$0.1\% above AnomalyAgent, with the highest AUROC on two datasets and the highest F1-max on three.

\begin{figure}
  \centering
  \includegraphics[width=1\linewidth,height=0.45\textheight,keepaspectratio]{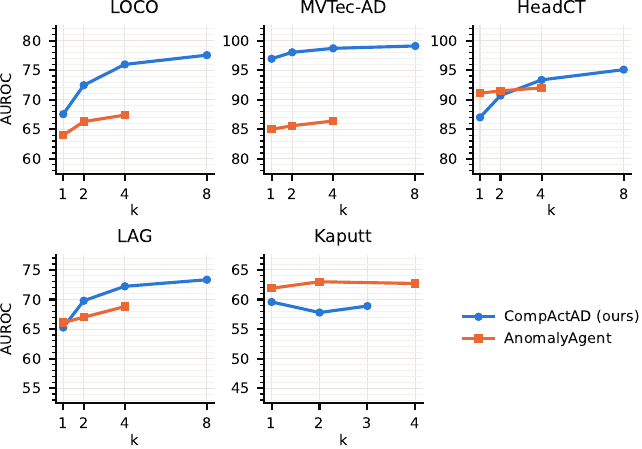}
    \caption{Effect of the number of shots on AnomalyAgent's benchmark. AUROC (\%) of CompActAD at $k\in\{1,2,4,8\}$ ($k\in\{1,2,3\}$ on Kaputt, which has 3 native references) and of AnomalyAgent at $k\in\{1,2,4\}$, as reported in~\cite{anomalyagent}. At $k=1$, CompActAD reduces to its appearance score (\cref{sec:method}).}
  \label{fig:2}
\end{figure}

\subsection{Effect of the number of shots}
\cref{fig:2} extends the comparison with AnomalyAgent to $k=1$ and CompActAD to $k=8$. From $k=1$ to $k=4$ ($k=3$ on Kaputt), CompActAD's AUROC improves by $+$4.6\% on average, compared to $+$1.8\% for AnomalyAgent, and it continues to improve at $k=8$ on all four datasets that provide enough references. At $k=1$, where CompActAD reduces to its appearance score, it already leads AnomalyAgent on MVTec-AD and LOCO, adding LAG at $k=2$ and HeadCT at $k=4$. On Kaputt, the only dataset whose categories mix many items with only a few references each, calibrating each item on its own references lowers AUROC (\cref{sec:ablation}). These observations support the idea that language- and MLLM-based methods such as AnomalyAgent depend more on text prompts and MLLM pretraining priors, which are available even at low or zero shots, whereas CompActAD draws all its evidence from the references, so additional references directly strengthen the two nearest-neighbor scores.

\subsection{Comparison with language-free methods}
We also compare CompActAD with its language-free reference-based lineage in \cref{tab:t3}. At $k=4$, CompActAD achieves the best MVTec-AD AUROC, AP and F1-max and the best VisA F1-max among the compared methods, and is within 0.2\% of the best VisA AUROC and AP, achieved by DuoAD. CompActAD thus matches methods specialized for structural anomalies, while the same configuration also detects logical anomalies (\cref{tab:t1}).

\begin{table}
    \caption{Performance comparison at $k=4$ with language- and training-free FSAD methods on MVTec-AD and VisA, reported in AUROC, AP and F1-max (\%). SPADE and PatchCore results are from WinCLIP's evaluation~\cite{winclip}; other baseline results are from their respective papers. CompActAD cells are average scores over 12 seeds for shot draws. The variation is in Table~\ref{tab:s-h}. Best results are in \textbf{bold} and second best are \underline{underlined}.}
  \label{tab:t3}
  \centering
  \footnotesize
  \setlength{\tabcolsep}{3pt}
  \begin{adjustbox}{max width=\linewidth}
  \begin{tabular}{@{}lcccccc@{}}
    \toprule
     & \multicolumn{3}{c}{MVTec-AD} & \multicolumn{3}{c}{VisA} \\
    \cmidrule(lr){2-4} \cmidrule(lr){5-7}
    Method & AUROC & AP & F1-max & AUROC & AP & F1-max \\
    \midrule
    SPADE & 84.8 & 92.5 & 91.5 & 81.7 & 83.4 & 82.1 \\
    PatchCore & 88.8 & 94.5 & 92.6 & 85.3 & 87.5 & 84.3 \\
    AnomalyDINO & 97.7 & 98.7 & 96.6 & 92.6 & 92.9 & 88.8 \\
    SubspaceAD & 98.0 & 99.0 & --- & 94.7 & 94.3 & --- \\
    Hyper-FSAD & 96.9 & 98.3 & 97.1 & 94.8 & 94.7 & 91.7 \\
    DuoAD & \underline{98.5} & \underline{99.1} & \underline{97.8} & \textbf{95.5} & \textbf{95.6} & \underline{92.0} \\ \midrule
    CompActAD & \textbf{98.69} & \textbf{99.37} & \textbf{97.91} & \underline{95.31} & \underline{95.43} & \textbf{92.21} \\
    \bottomrule
  \end{tabular}
  \end{adjustbox}
\end{table}

\subsection{Ablation study}\label{sec:ablation}
To demonstrate the effectiveness of each component, we conduct an ablation study in \cref{tab:t5}. First, we evaluate the appearance score and the composition score individually, by using $s_{\text{app}}$ and $s_{\text{comp}}$ directly as anomaly scores (\emph{Appearance} and \emph{Composition} in \cref{tab:t5}). Then, we evaluate CompActAD without the composition-activated gate by summing the two scores after calibration, i.e., $s = \hat{s}_{\text{app}} + \hat{s}_{\text{comp}}$ (\emph{No gate}). Further, we evaluate CompActAD without rotated reference views, where $\mathcal{V} = \{v_{i,1}\}_{i=1}^{k}$ consists of the $k$ unrotated references only (\emph{No rotation}), and without aggregating patch features from multiple transformer blocks, i.e., $\mathcal{L} = \{30\}$ (\emph{Single block}).

From \cref{tab:t5}, the full CompActAD achieves higher AUROC than the appearance score alone on four of the six datasets, and lower AUROC on HeadCT and Kaputt, with the largest gain on LOCO ($+$2.7\%) at $k=4$ ($k=3$ on Kaputt). This demonstrates that the additional evidence the composition score provides via the gate is valuable for capturing more anomalies. The largest gain on LOCO is expected, as it is the only dataset out of the full suite that is built around logical anomalies. On Kaputt specifically, CompActAD falls below the appearance score alone because of our calibration rather than the composition score: calibrating the appearance score alone lowers its Kaputt AUROC to 59.05, close to CompActAD's 58.89 (Supplementary \cref{sec:supp_limitations}).

Replacing the composition-activated gate with the sum lowers AUROC on four of the six datasets, most on HeadCT ($-$11.6\%). Without the gate, AUROC increases to 79.84\% on LOCO and 73.16\% on LAG. This shows that while the gate limits the composition score for queries whose normal fluctuations are not logical anomalies through reference calibration, it can also limit composition evidence that is valuable on LOCO and LAG. Overall, the gate is advantageous in a generalist setting where the target datasets span both logical and structural anomalies. Lastly, \cref{tab:t5} shows that adding rotated views to $\mathcal{V}$ and aggregating features over four blocks each improve AUROC on four of the six datasets.

\begin{table}
\caption{Ablation study. AUROC (\%) at $k=4$ ($k=3$ on Kaputt), averaged over 12 shot draws (Kaputt: its fixed references). Each row removes one component of CompActAD: \emph{Appearance} and \emph{Composition} use one score alone; \emph{No gate} sums the two reference-calibrated scores; \emph{No rotation} uses only the unrotated references; \emph{Single block} uses one block instead of four. Best results are in \textbf{bold} and second best are \underline{underlined}.}
  \label{tab:t5}
  \centering
  \footnotesize
  \setlength{\tabcolsep}{3pt}
  \begin{adjustbox}{max width=\linewidth}
  \begin{tabular}{@{}lcccccc@{}}
    \toprule
    Ablation & LOCO & MVTec & VisA & HeadCT & LAG & Kaputt \\
    \midrule
    Appearance & 73.26 & \underline{98.61} & \underline{95.27} & \underline{93.40} & 72.12 & \textbf{63.44} \\
    Composition & 72.23 & 79.11 & 73.87 & 60.81 & 70.63 & 55.46 \\
    No gate & \textbf{79.84} & 97.49 & 91.43 & 81.74 & \textbf{73.16} & 55.29 \\
    No rotation & \underline{76.16} & 97.65 & 94.98 & \textbf{94.91} & 70.68 & 56.22 \\
    Single block & 75.37 & 98.52 & 93.71 & 92.90 & \underline{73.02} & \underline{59.40} \\
    CompActAD & 75.97 & \textbf{98.69} & \textbf{95.31} & 93.35 & 72.23 & 58.89 \\
    \bottomrule
  \end{tabular}
  \end{adjustbox}
\end{table}

\subsection{Sensitivity study}\label{sec:sensitivity}
We examine CompActAD's sensitivity to its hyperparameters $T$, $c$ and $K$ in \cref{tab:t6}, based on average AUROC at $k=4$. Every setting in the grid lies between 81.98 and 82.90 (a range of 0.9\%), showing low sensitivity. Results on individual datasets are in Supplementary \cref{sec:sens_per_set}.

\begin{table}
  \caption{Sensitivity to the hyperparameters. Average AUROC (\%) over the six datasets at $k=4$, varying (top) the gate's temperature $T$ and margin $c$ at $K=32$ and (bottom) the number of visual words $K$ at $T=0.25$, $c=1$. The default setting is $T=0.25$, $c=1$ and $K=32$, marked with $^{\ast}$. In each block, best results are in \textbf{bold} and second best are \underline{underlined}.}
  \label{tab:t6}
  \centering
  \footnotesize
  \setlength{\tabcolsep}{3pt}
  \begin{adjustbox}{max width=\linewidth}
  \begin{tabular}{@{}lcccccc@{}}
    \toprule
    $T$ \textbackslash{} $c$ & 0 & 0.5 & 1.0 & 1.5 & 2.0 & 3.0 \\
    \midrule
    0.125 & 82.47 & 82.49 & 82.24 & 82.18 & 82.07 & 81.98 \\
    0.25 & 82.43 & 82.74 & 82.41$^{\ast}$ & 82.26 & 82.15 & 82.00 \\
    0.5 & 82.29 & 82.77 & 82.78 & 82.58 & 82.38 & 82.14 \\
    1 & 82.08 & 82.51 & 82.79 & \textbf{82.90} & \underline{82.82} & 82.56 \\
    \midrule
    $K$ &  &  & 8 & 16 & 32 & 64 \\
    \midrule
    &  &  & 82.32 & \textbf{82.50} & \underline{82.41}$^{\ast}$ & 82.33 \\
    \bottomrule
  \end{tabular}
  \end{adjustbox}
\end{table}

\begin{figure*}
  \centering
  \includegraphics[width=1\linewidth,height=0.45\textheight,keepaspectratio]{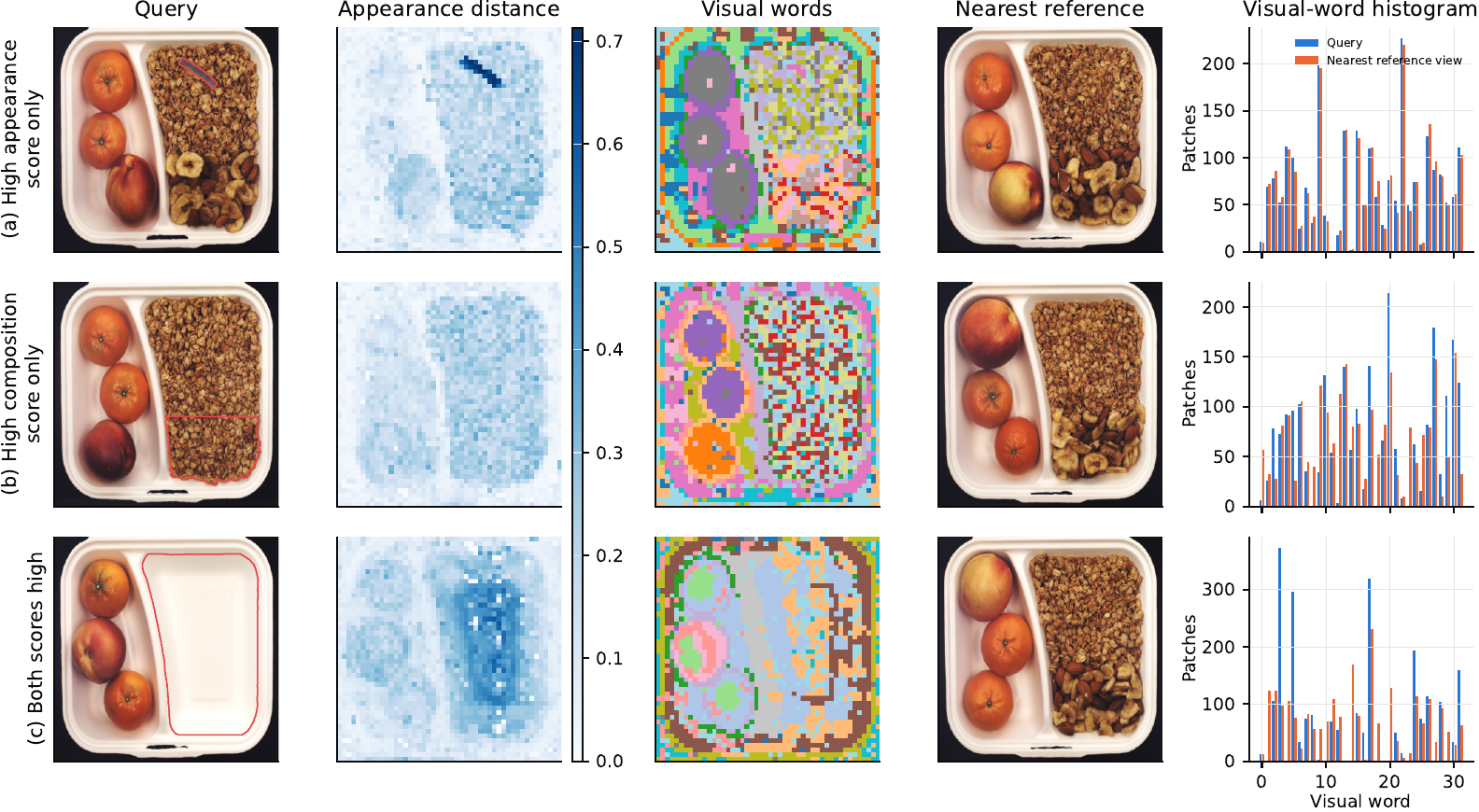}
  \caption{Qualitative examples of anomalies detected by the appearance score, the composition score, or both. Rows: (a) high appearance score only, (b) high composition score only, (c) both scores high. Columns, from left: the query with its ground-truth outline, the appearance distance $d_j(q)$ of each patch (\cref{eq:app_blockmean}), the visual word assigned to each patch, the nearest reference view, and the visual-word histograms of the query and that view. A high appearance score appears as a dark region in the distance map (a, c); a high composition score appears as a mismatch between the two histograms (b, c). The visual words and histograms are from block 30.}
  \label{fig:5}
\end{figure*}

\subsection{Computation cost}
Following previous reference-based methods~\cite{anomalydino,subspacead}, we measure the computation cost of CompActAD by its runtime. At $k=4$, processing one query image takes 193~ms end-to-end on one NVIDIA RTX 5000 Ada GPU with a batch size of 1. The largest parts are the appearance nearest-neighbor search at 81~ms, which scales roughly linearly with $k$, and the ViT-g pass at 73~ms, followed by 37~ms for image loading and preprocessing, and about 1~ms for the composition score, calibration and gate combined. The reference set of each category is processed once, in 9.1~s, and is shared by all of the queries of that category. More details are provided in Supplementary \cref{sec:supp_comp_time}.

\subsection{Qualitative results}\label{sec:qualitative}

In \cref{fig:5}, we visualize the qualitative behavior of CompActAD on the LOCO category breakfast box; the rows and columns are explained in the \cref{fig:5} caption, and examples from the other LOCO categories are in Supplementary \cref{sec:supp_qual}. In the appearance distance maps of \cref{fig:5} (a) and (c), the anomalous region is visible as a dark region with high contrast, as its patches are far from their nearest reference patches, in contrast with \cref{fig:5} (b), where the overall distance map has low contrast. In the visual-word maps, we observe that patches that belong to similar objects or sub-object variations are assigned the same visual word. When comparing the visual-word histograms, the query and nearest reference histograms differ little in (a), where the composition score is low, while they are visibly different in (b) and (c).
\section{Conclusion}
\label{sec:conclusion}
We presented CompActAD, a language- and training-free few-shot anomaly detector for both structural and logical anomalies. Its composition score extends patch nearest-neighbor matching to the visual-word composition of an image, capturing logical anomalies from the same patch tokens without segmentation models, language priors or training, and its composition-activated gate smoothly adds this evidence as it exceeds the normal variation of the references. Under one unified setting, CompActAD achieves state-of-the-art average AUROC and F1-max at two and four shots on AnomalyAgent's benchmark, surpassing language-based, agentic and trained methods, and the highest MVTec-AD performance among all compared methods. CompActAD also benefits more from additional references than AnomalyAgent, as it draws all its evidence from the references; conversely, at low shot counts, language-based methods retain their advantage on some datasets. However, our calibration lowers AUROC on Kaputt's unique mixed-item categories, which we discuss as a limitation in Supplementary \cref{sec:supp_limitations}. Lastly, adapting CompActAD to pixel-level FSAD would be an interesting direction for future work.
\section{LLM Usage Statement}
\label{sec:llm_use}
The authors take full responsibility for all submitted content, including the accuracy, originality, and validity of all scientific claims, regardless of any LLM or AI tool use. During the preparation of this work, Claude Code (Anthropic) was used to generate initial code for the model implementation and the plotting of figures, all of which was subsequently reviewed, edited, and approved by the authors. No visual materials were directly created using text-to-image generative AI. Additionally, Claude assisted in editing and refining author-produced content regarding general writing and prose, the overview figure, related work and citations, research ideas and hypotheses, and the design and analysis of experiments. No LLMs or AI tools were used to generate or annotate datasets, nor were they used to obtain reviewer-style feedback on the manuscript.
{
    \small
    \bibliographystyle{ieeenat_fullname}
    \bibliography{main}
}

% \input{sec/X_suppl}     % SUBMISSION VERSION
\clearpage
\setcounter{page}{1}
\maketitlesupplementary
\renewcommand{\topfraction}{0.9}
\renewcommand{\bottomfraction}{0.8}
\renewcommand{\textfraction}{0.07}
\renewcommand{\floatpagefraction}{0.75}

\section{Additional Experimental Details}\label{sec:supp_exp}

\subsection{Dataset details}
\noindent\textbf{MVTec-AD}~\cite{bergmann2019mvtec} contains 15 industrial categories, 10 objects and 5 textures, with predominantly structural anomalies such as scratches, dents and contamination.

\noindent\textbf{MVTec LOCO AD}~\cite{bergmann2022beyond} contains 5 industrial categories with both structural anomalies and logical anomalies, which violate constraints on the presence, number or arrangement of components.

\noindent\textbf{VisA}~\cite{zou2022spot} contains 12 industrial categories, several of which show complex structures or multiple instances per image.

\noindent\textbf{HeadCT}~\cite{salehi2021multiresolution} contains head CT slices, where anomalies are brain hemorrhages.

\noindent\textbf{LAG}~\cite{li2019attention} contains retinal fundus images, where anomalies are glaucomatous eyes. As F1-max depends on the anomaly share, we compute LAG's F1-max on all glaucoma queries and a per-seed random subset of normal queries that matches the 68.5\% anomaly share of AnomalyAgent's evaluation; AUROC uses all queries.

\noindent\textbf{Kaputt}~\cite{hofer2025kaputt} contains logistics images of packaged items, grouped by packaging material, where each test query includes up to three reference images of the same item. We evaluate on the 4,312 items with three references, using each query's own references, whereas AnomalyAgent~\cite{anomalyagent} samples its references from the training set.

\subsection{Baseline details}
Methods marked $^\dagger$ are trained by gradient-based optimization, on auxiliary datasets or, for PromptAD, on the $k$ references; all other methods are training-free.

\subsubsection{Main comparison}
All results in this comparison are taken from AnomalyAgent~\cite{anomalyagent}, where further implementation details are given.

\noindent\textbf{PatchCore}~\cite{patchcore} scores each query patch by its distance to a memory bank of reference patch features.

\noindent\textbf{WinCLIP+}~\cite{winclip} combines CLIP-based scoring with prompt ensembles and window-based features, extended with reference patches in the few-shot setting.

\noindent\textbf{Mem0}~\cite{mem0} is a general-purpose memory layer for LLM agents, which AnomalyAgent adapts into an agentic anomaly detection baseline.

\noindent\textbf{AprilGAN}$^\dagger$~\cite{aprilgan} adapts CLIP with learnable layers trained on auxiliary anomaly data and compares the query with reference features in the few-shot setting.

\noindent\textbf{InCTRL}$^\dagger$~\cite{inctrl} learns from auxiliary data to score the residuals between the query and the few-shot references.

\noindent\textbf{AnomalyAgent}~\cite{anomalyagent} is a training-free agentic framework in which an MLLM reasons about anomalies with an anomaly-centric toolset, grounded by a memory module of few-shot reference examples.

\subsubsection{Language-free comparison}

\noindent\textbf{SPADE}~\cite{spade} scores the query by nearest-neighbor matching of multi-level features from a pretrained CNN.

\noindent\textbf{AnomalyDINO}~\cite{anomalydino} matches DINOv2 patch features of the query to those of rotated references by cosine distance and pools the top 1\% of patches.

\noindent\textbf{SubspaceAD}~\cite{subspacead} models the references' DINOv2 features with a PCA subspace and scores the query by its reconstruction residuals.

\noindent\textbf{Hyper-FSAD}~\cite{hyperfsad} selects support patches for each query patch with sparsemax and additionally uses the backbone's global token.

\noindent\textbf{DuoAD}~\cite{duoad} selects augmented views automatically and reweights patch scores by the attention of the global token.

SPADE and PatchCore results are taken from WinCLIP's evaluation~\cite{winclip}, which is why the PatchCore results differ from those in the main comparison. The other results are taken from each method's paper, in its default setting.

\subsubsection{Language-based comparison}

\noindent\textbf{PromptAD}$^\dagger$~\cite{promptad} learns prompts for CLIP from the $k$ normal references alone.

\noindent\textbf{KAG-prompt}$^\dagger$~\cite{kagprompt} learns kernel-aware graph prompts for CLIP on auxiliary data.

\noindent\textbf{AdaptCLIP}$^\dagger$~\cite{adaptclip} adapts CLIP with lightweight visual and textual adapters trained on auxiliary data, and compares the query with the references.

\noindent\textbf{UniVAD}~\cite{univad} is a training-free method that segments images into components with language-grounded segmentation and matches the query's components and patches with those of the references.

Results in \cref{tab:language} are taken from each method's paper; UniVAD's two- and four-shot results are read from its Figure~7, as it reports them only graphically. WinCLIP+ is described above.

\section{Additional Results}\label{sec:supp_results}

\subsection{Variation over random seeds}
\cref{tab:s-h} reports the spread of our results over the twelve seeds, each of which sets both the shot draw and the k-means initialization.

\subsection{Detailed results (per category and number of shots)}
\cref{tab:s-i-mvtec,tab:s-i-visa,tab:s-i-loco,tab:s-i-kaputt} report our results per category (per material on Kaputt) for every number of shots. HeadCT and LAG each consist of a single category, so their results are given in the main paper and in \cref{tab:s-h}.

\subsection{Additional language-based baselines}\label{sec:more_language_comp}
\cref{tab:language} compares CompActAD with language-based few-shot methods that were not evaluated on AnomalyAgent's benchmark, on the datasets each method reports. None of these methods uses category-specific information beyond the $k$ normal references; where language is used, it enters only through generic prompt templates and the category name. Two logical anomaly detectors fall outside this comparison because they receive category-specific logical hints. LogSAD~\cite{logsad} is given each category's logical constraints in text, taken from the MVTec LOCO dataset description, such as which components a normal image must contain and how many; with these, it reaches 86.3\% AUROC on LOCO at four shots. LogicAD~\cite{logicad} guides its vision-language model with manually written, task-specific prompts on the positions and counts of objects, and additionally reports AUROC on the logical anomalies of LOCO only.

\begin{table}[!htb]
  \caption{Comparison with language-based few-shot methods. Image-level AUROC (\%) with $k$ normal references. Best results are in \textbf{bold} and second best are \underline{underlined}. $^{\dagger}$Trained by gradient-based optimization: PromptAD on the $k$ references, KAG-prompt and AdaptCLIP on auxiliary datasets. \textsuperscript{\S}Read from Figure~7 of UniVAD~\cite{univad}.}
  \label{tab:language}
  \centering
  \footnotesize
  \setlength{\tabcolsep}{1.5pt}
  \begin{tabular}{@{}lccccccccc@{}}
    \toprule
     & \multicolumn{3}{c}{MVTec-AD} & \multicolumn{3}{c}{VisA} & \multicolumn{3}{c}{LOCO} \\
    \cmidrule(lr){2-4} \cmidrule(lr){5-7} \cmidrule(lr){8-10}
    $k$ & 1 & 2 & 4 & 1 & 2 & 4 & 1 & 2 & 4 \\
    \midrule
    WinCLIP+ & 93.1 & 94.4 & 95.2 & 83.8 & 84.6 & 87.3 & --- & --- & --- \\
    PromptAD$^{\dagger}$ & 94.6 & 95.7 & 96.6 & 86.9 & 88.3 & 89.1 & --- & --- & --- \\
    KAG-prompt$^{\dagger}$ & 95.8 & 96.6 & 97.1 & 91.6 & 92.7 & 93.3 & --- & --- & --- \\
    AdaptCLIP$^{\dagger}$ & 94.5 & 95.7 & 96.6 & 90.5 & 92.2 & 93.1 & --- & --- & --- \\
    UniVAD & \textbf{97.8} & \underline{98.0}\textsuperscript{\S} & \underline{98.3}\textsuperscript{\S} & \textbf{93.5} & \underline{93.8}\textsuperscript{\S} & \underline{94.2}\textsuperscript{\S} & \textbf{71.0} & \textbf{73.5}\textsuperscript{\S} & \underline{75.7}\textsuperscript{\S} \\ \midrule
    CompActAD & \underline{96.93} & \textbf{98.01} & \textbf{98.69} & \underline{93.20} & \textbf{94.75} & \textbf{95.31} & \underline{67.56} & \underline{72.45} & \textbf{75.97} \\
    \bottomrule
  \end{tabular}
\end{table}

From \cref{tab:language}, we observe that CompActAD also outperforms the other language-based FSAD methods on VisA at $k=2$ and $k=4$ and on MVTec-AD at $k=4$, and is on par on MVTec-AD at $k=2$ and on LOCO at $k=4$, while always outperforming WinCLIP+ and the trained PromptAD, KAG-prompt and AdaptCLIP, even at one shot. Compared to UniVAD, which also uses patch nearest-neighbor matching, its additional use of language possibly gives it an advantage over CompActAD at low $k$, while CompActAD is able to compensate with just one additional shot on MVTec-AD and VisA, and three on LOCO.

\subsection{Backbone}
\cref{tab:s-a} compares our default backbone, DINOv2 ViT-g/14~\cite{dinov2}, with DINOv3 ViT-B/16 and DINOv3 ViT-7B/16~\cite{dinov3}, keeping all other settings fixed.

\subsection{Sensitivity per dataset}\label{sec:sens_per_set}
\cref{tab:s-g,tab:s-g-k} show the sensitivity study of the main paper by dataset.

\section{Detailed computation cost}\label{sec:supp_comp_time}
\cref{tab:s-f} shows the runtime and memory of CompActAD for each number of shots in detail.

\section{Additional qualitative results}\label{sec:supp_qual}
\begin{figure*}[!p]
  \centering
  \includegraphics[width=\linewidth,height=0.40\textheight,keepaspectratio]{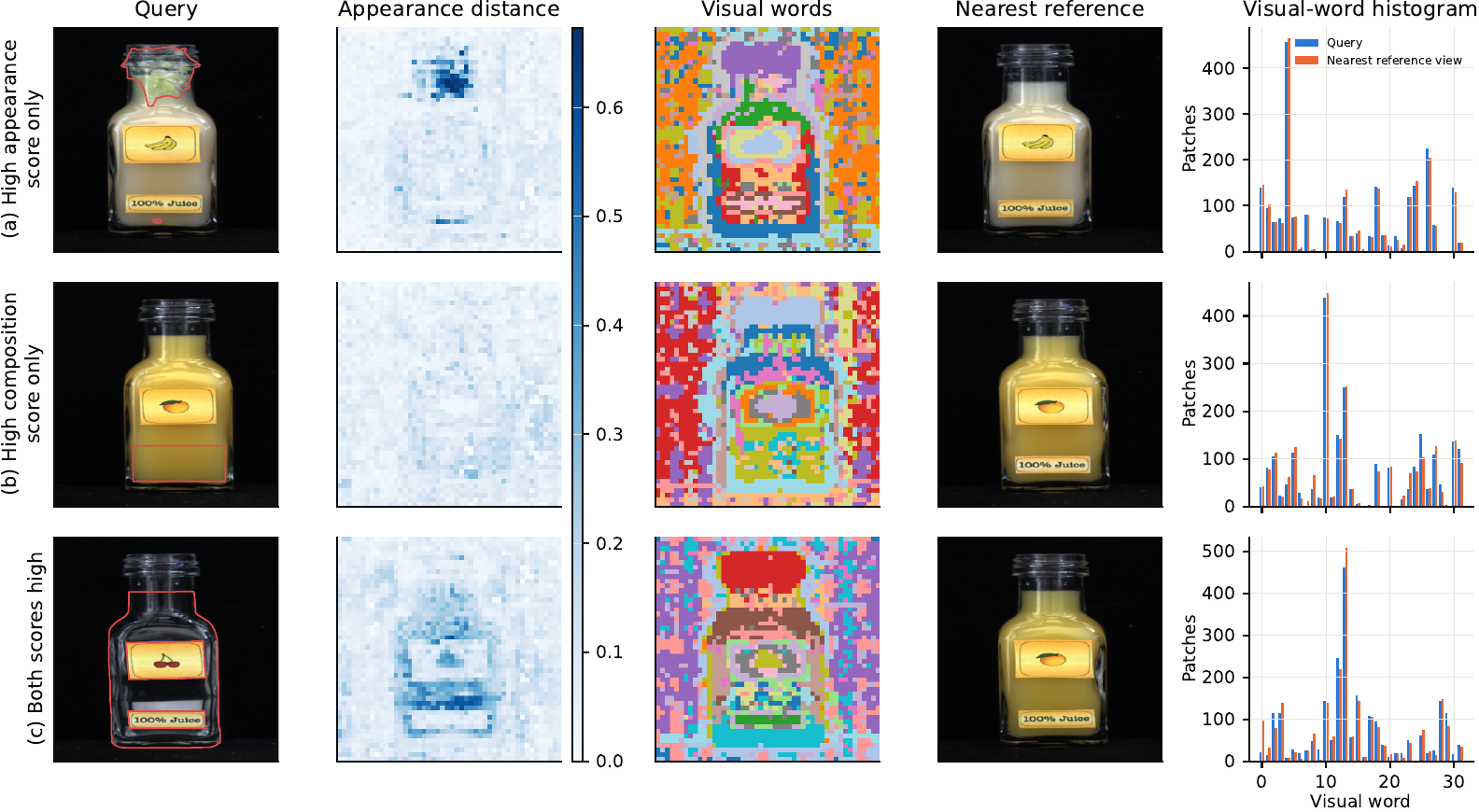}
  \caption{Qualitative results on LOCO juice bottle. Rows and columns as in Figure~\ref{fig:5}.}
  \label{fig:s-j-juice-bottle}
\end{figure*}

\begin{figure*}[!p]
  \centering
  \includegraphics[width=\linewidth,height=0.40\textheight,keepaspectratio]{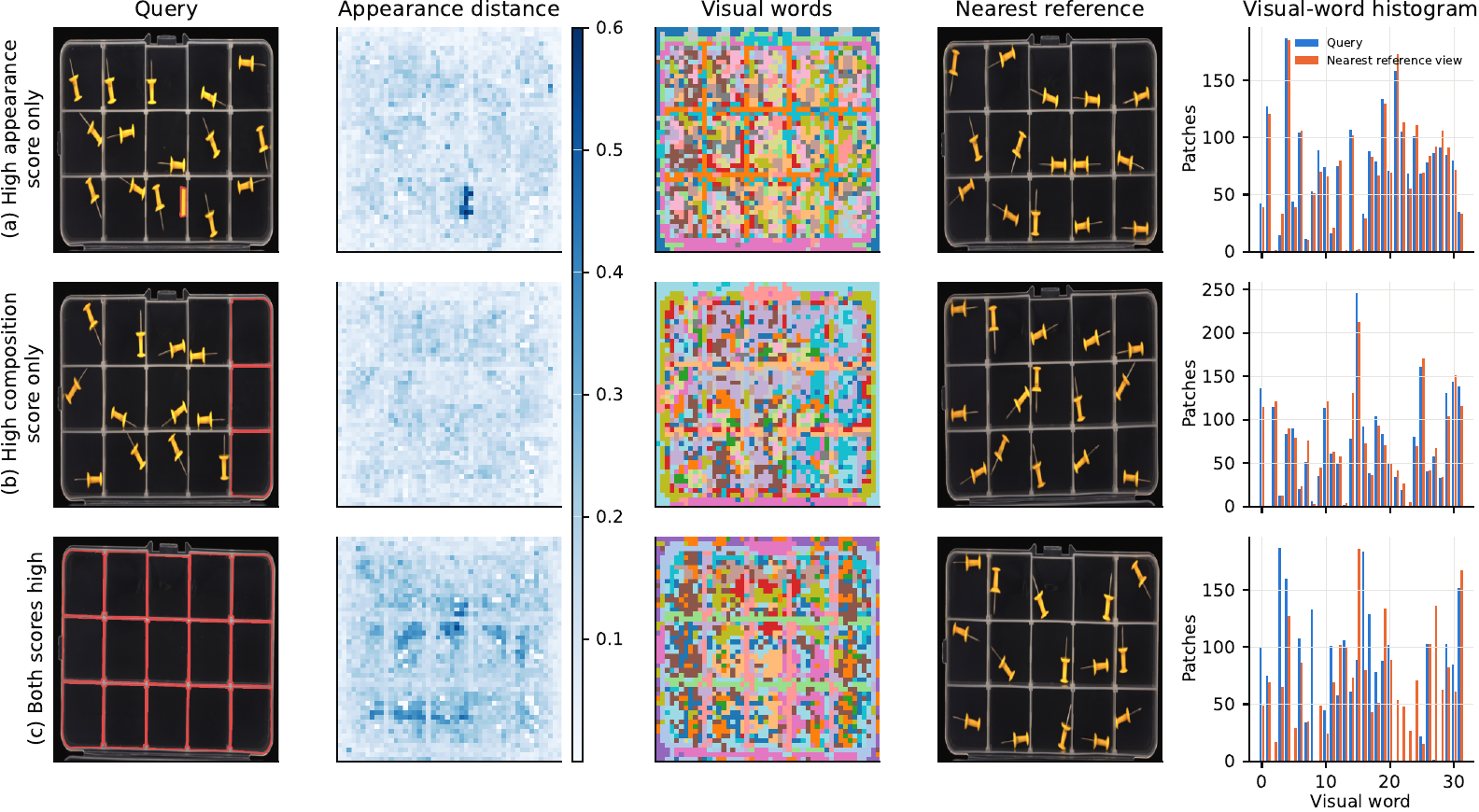}
  \caption{Qualitative results on LOCO pushpins. Rows and columns as in Figure~\ref{fig:5}.}
  \label{fig:s-j-pushpins}
\end{figure*}

\begin{figure*}[!p]
  \centering
  \includegraphics[width=\linewidth,height=0.40\textheight,keepaspectratio]{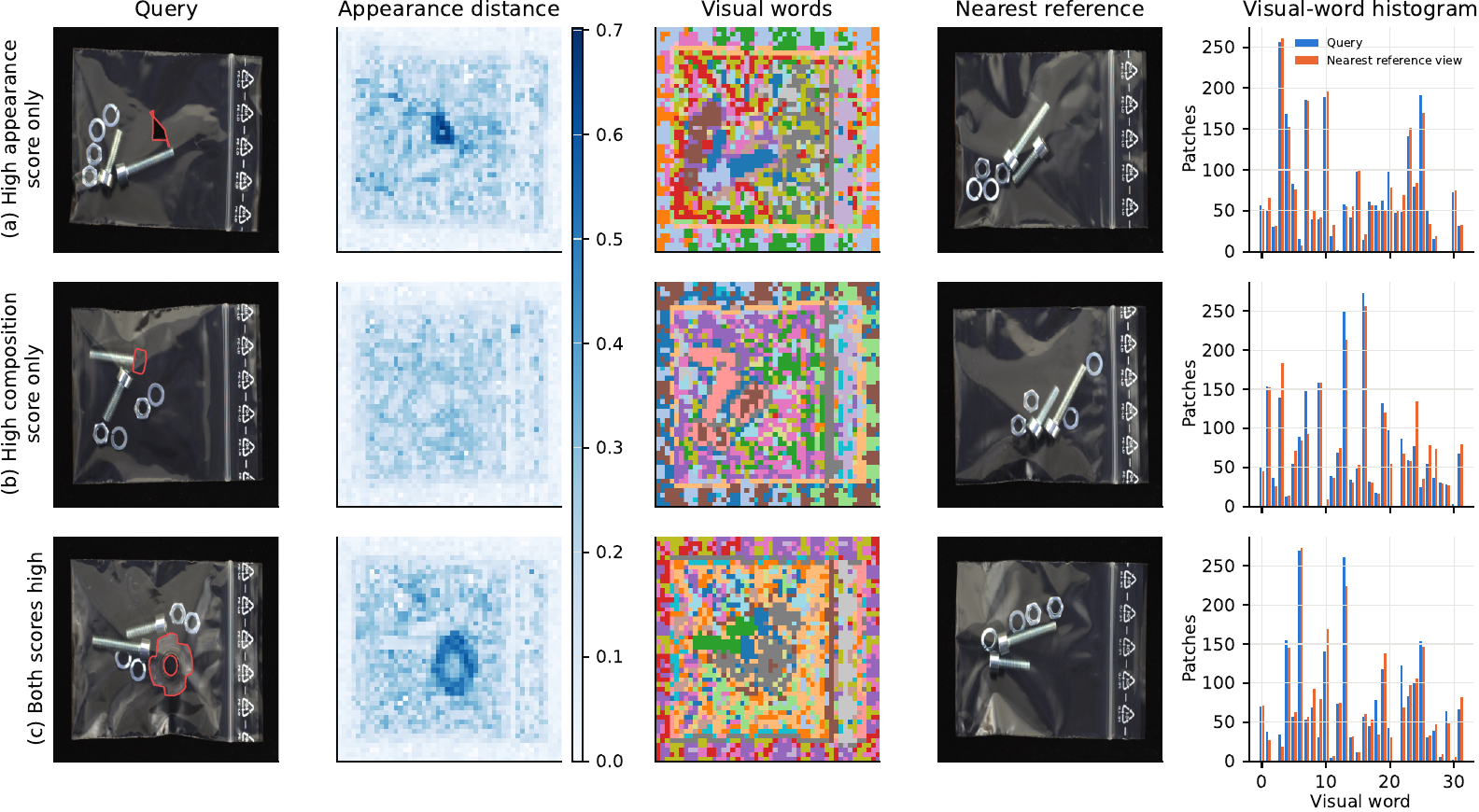}
  \caption{Qualitative results on LOCO screw bag. Rows and columns as in Figure~\ref{fig:5}.}
  \label{fig:s-j-screw-bag}
\end{figure*}

\begin{figure*}[!p]
  \centering
  \includegraphics[width=\linewidth,height=0.40\textheight,keepaspectratio]{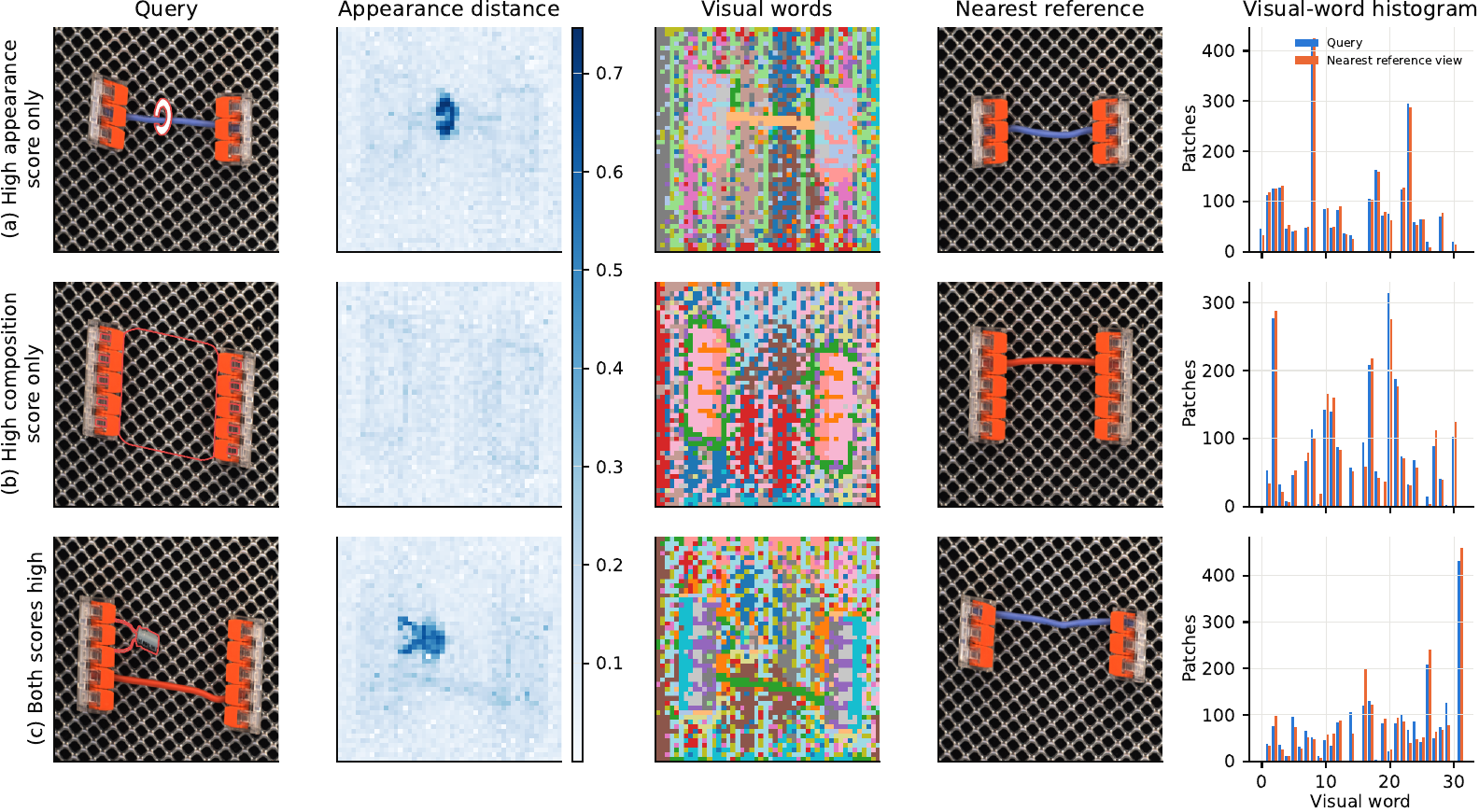}
  \caption{Qualitative results on LOCO splicing connectors. Rows and columns as in Figure~\ref{fig:5}.}
  \label{fig:s-j-splicing-connectors}
\end{figure*}

\cref{fig:s-j-juice-bottle,fig:s-j-pushpins,fig:s-j-screw-bag,fig:s-j-splicing-connectors} show examples from the other LOCO categories, in the same layout as Figure~\ref{fig:5}.

\section{Limitation}\label{sec:supp_limitations}
The main limitation of CompActAD is its performance at low shot counts ($k=1$, and $k=2$ on some datasets), which is expected, as CompActAD relies solely on the reference images and uses no language prior. For the same reason, CompActAD is undefined for zero-shot anomaly detection. Nevertheless, already at $k=2$, CompActAD achieves the highest average AUROC and F1-max on AnomalyAgent's benchmark, and it benefits more from additional shots than AnomalyAgent (\cref{fig:2}).

Our calibration is also limited on Kaputt. Unlike the other datasets, Kaputt's categories are packaging materials, each containing many items with their own references, and we compute the calibration statistics (the medians and the threshold $\tau$) over each query item's own references. On the other datasets, all queries ranked within one AUROC share the same references, and thus the same calibration median, so calibrating cannot change their ranking, whereas on Kaputt each material's AUROC ranks queries of many items, each calibrated on its own references. Calibrating the appearance score per item lowers its Kaputt AUROC from 63.44 to 59.05, and adding the gated composition score leaves it nearly unchanged (58.89). This is why CompActAD scores below the appearance score alone on Kaputt in \cref{tab:t5}, whereas averaged over the six datasets, CompActAD remains $+$0.45\% above the equally calibrated appearance score. Notably, the uncalibrated appearance score alone would exceed AnomalyAgent on Kaputt (63.44 vs.\ 62.7 AUROC), indicating that CompActAD's gap to AnomalyAgent there stems from our calibration rather than from the absence of language priors.

\clearpage

\begin{table*}[!tp]
  \caption{Variation over random seeds at $k=4$. Mean, standard deviation (sd), minimum and maximum of our AUROC, AP and F1-max (\%) over twelve seeds, each setting the shot draw and the k-means initialization. AP is reported on MVTec-AD and VisA, as in Table~\ref{tab:t3}. Kaputt is not shown, as its references and seed are fixed.}
  \label{tab:s-h}
  \centering
  \footnotesize
  \setlength{\tabcolsep}{4pt}
  \begin{adjustbox}{max width=\textwidth}
  \begin{tabular}{@{}l cc ccc ccc cc cc@{}}
    \toprule
     & \multicolumn{2}{c}{LOCO} & \multicolumn{3}{c}{MVTec-AD} & \multicolumn{3}{c}{VisA} & \multicolumn{2}{c}{HeadCT} & \multicolumn{2}{c}{LAG} \\
    \cmidrule(lr){2-3} \cmidrule(lr){4-6} \cmidrule(lr){7-9} \cmidrule(lr){10-11} \cmidrule(l){12-13}
    Statistic & AUROC & F1-max & AUROC & AP & F1-max & AUROC & AP & F1-max & AUROC & F1-max & AUROC & F1-max \\
    \midrule
    Mean & 75.97 & 81.03 & 98.69 & 99.37 & 97.91 & 95.31 & 95.43 & 92.21 & 93.35 & 90.65 & 72.23 & 84.15 \\
    sd   & 1.35  & 0.47  & 0.35  & 0.18  & 0.35  & 0.43  & 0.39  & 0.57  & 1.90  & 2.08  & 3.91  & 1.18 \\
    Min  & 73.96 & 80.36 & 97.77 & 99.03 & 97.27 & 94.36 & 94.72 & 91.08 & 89.96 & 85.45 & 61.80 & 81.61 \\
    Max  & 77.83 & 82.04 & 99.08 & 99.60 & 98.38 & 95.80 & 95.88 & 93.21 & 96.27 & 92.89 & 76.69 & 86.26 \\
    \bottomrule
  \end{tabular}
  \end{adjustbox}
\end{table*}

\begin{table*}[!tp]
  \caption{Per-category results on MVTec-AD. Our AUROC, AP and F1-max (\%) with $k\in\{1,2,4,8\}$, averaged over twelve seeds.}
  \label{tab:s-i-mvtec}
  \centering
  \small
  \setlength{\tabcolsep}{4pt}
  \begin{tabular}{@{}lcccccccccccc@{}}
    \toprule
     & \multicolumn{3}{c}{$k$ = 1} & \multicolumn{3}{c}{$k$ = 2} & \multicolumn{3}{c}{$k$ = 4} & \multicolumn{3}{c}{$k$ = 8} \\
    \cmidrule(lr){2-4} \cmidrule(lr){5-7} \cmidrule(lr){8-10} \cmidrule(lr){11-13}
    Category & AUROC & AP & F1-max & AUROC & AP & F1-max & AUROC & AP & F1-max & AUROC & AP & F1-max \\
    \midrule
    bottle & 99.99 & 100.00 & 99.93 & 100.00 & 100.00 & 100.00 & 100.00 & 100.00 & 100.00 & 100.00 & 100.00 & 100.00 \\
    cable & 93.49 & 96.80 & 91.07 & 95.31 & 97.57 & 92.09 & 96.57 & 98.16 & 93.23 & 97.81 & 98.78 & 94.41 \\
    capsule & 85.55 & 96.28 & 94.86 & 89.43 & 96.97 & 96.38 & 95.86 & 99.03 & 97.42 & 97.84 & 99.50 & 98.26 \\
    carpet & 99.96 & 99.99 & 99.81 & 99.93 & 99.98 & 99.49 & 99.97 & 99.99 & 99.81 & 99.97 & 99.99 & 99.86 \\
    grid & 100.00 & 100.00 & 100.00 & 100.00 & 100.00 & 100.00 & 99.99 & 100.00 & 99.93 & 100.00 & 100.00 & 100.00 \\
    hazelnut & 98.92 & 99.48 & 97.97 & 99.91 & 99.95 & 99.17 & 99.84 & 99.92 & 99.23 & 99.94 & 99.97 & 99.47 \\
    leather & 100.00 & 100.00 & 100.00 & 100.00 & 100.00 & 100.00 & 100.00 & 100.00 & 100.00 & 100.00 & 100.00 & 100.00 \\
    metal nut & 99.97 & 99.99 & 99.87 & 100.00 & 100.00 & 100.00 & 100.00 & 100.00 & 100.00 & 100.00 & 100.00 & 100.00 \\
    pill & 96.87 & 99.42 & 96.33 & 97.06 & 99.46 & 96.53 & 97.49 & 99.54 & 96.97 & 98.03 & 99.64 & 97.43 \\
    screw & 90.31 & 96.76 & 89.75 & 93.03 & 97.73 & 91.45 & 94.40 & 98.17 & 93.05 & 94.92 & 98.36 & 93.29 \\
    tile & 100.00 & 100.00 & 100.00 & 100.00 & 100.00 & 100.00 & 100.00 & 100.00 & 100.00 & 100.00 & 100.00 & 100.00 \\
    toothbrush & 96.81 & 98.80 & 95.25 & 98.77 & 99.52 & 98.30 & 99.07 & 99.65 & 98.04 & 99.79 & 99.92 & 99.44 \\
    transistor & 92.30 & 91.46 & 85.20 & 97.05 & 95.86 & 90.33 & 97.35 & 96.22 & 91.86 & 98.30 & 97.58 & 93.04 \\
    wood & 99.84 & 99.95 & 99.31 & 99.76 & 99.92 & 99.11 & 99.79 & 99.93 & 99.17 & 99.71 & 99.91 & 99.17 \\
    zipper & 99.90 & 99.97 & 99.51 & 99.95 & 99.99 & 99.68 & 99.99 & 100.00 & 99.86 & 100.00 & 100.00 & 100.00 \\
    \midrule
    Mean & 96.93 & 98.59 & 96.59 & 98.01 & 99.13 & 97.50 & 98.69 & 99.37 & 97.91 & 99.09 & 99.58 & 98.29 \\
    \bottomrule
  \end{tabular}
\end{table*}

\begin{table*}[!tp]
  \caption{Per-category results on VisA. Our AUROC, AP and F1-max (\%) with $k\in\{1,2,4,8\}$, averaged over twelve seeds.}
  \label{tab:s-i-visa}
  \centering
  \small
  \setlength{\tabcolsep}{4pt}
  \begin{tabular}{@{}lcccccccccccc@{}}
    \toprule
     & \multicolumn{3}{c}{$k$ = 1} & \multicolumn{3}{c}{$k$ = 2} & \multicolumn{3}{c}{$k$ = 4} & \multicolumn{3}{c}{$k$ = 8} \\
    \cmidrule(lr){2-4} \cmidrule(lr){5-7} \cmidrule(lr){8-10} \cmidrule(lr){11-13}
    Category & AUROC & AP & F1-max & AUROC & AP & F1-max & AUROC & AP & F1-max & AUROC & AP & F1-max \\
    \midrule
    candle & 94.29 & 94.65 & 89.61 & 94.25 & 94.24 & 89.77 & 94.50 & 94.52 & 90.07 & 94.79 & 94.73 & 90.36 \\
    capsules & 96.13 & 98.00 & 92.81 & 97.39 & 98.60 & 94.11 & 97.61 & 98.69 & 94.31 & 97.61 & 98.73 & 94.60 \\
    cashew & 89.95 & 94.18 & 90.80 & 97.15 & 98.48 & 94.93 & 97.19 & 98.51 & 95.33 & 97.80 & 98.88 & 95.76 \\
    chewinggum & 98.69 & 99.25 & 97.72 & 99.00 & 99.41 & 98.38 & 98.80 & 99.31 & 97.94 & 98.97 & 99.40 & 98.22 \\
    fryum & 95.05 & 97.75 & 92.27 & 95.47 & 97.97 & 92.43 & 96.81 & 98.59 & 94.22 & 97.24 & 98.76 & 94.57 \\
    macaroni1 & 91.58 & 91.89 & 85.44 & 91.70 & 91.51 & 86.31 & 92.71 & 92.16 & 87.89 & 93.53 & 92.88 & 89.25 \\
    macaroni2 & 81.68 & 79.60 & 77.68 & 85.42 & 81.96 & 81.00 & 85.80 & 82.59 & 81.58 & 87.92 & 85.64 & 82.95 \\
    pcb1 & 91.29 & 90.66 & 86.64 & 92.88 & 91.98 & 89.37 & 94.13 & 93.07 & 92.30 & 94.66 & 93.38 & 93.26 \\
    pcb2 & 91.88 & 91.37 & 86.58 & 93.38 & 92.91 & 87.94 & 93.85 & 92.95 & 88.98 & 94.39 & 93.03 & 90.00 \\
    pcb3 & 94.90 & 95.83 & 89.61 & 95.80 & 96.49 & 90.70 & 96.95 & 97.29 & 92.34 & 97.83 & 98.04 & 93.97 \\
    pcb4 & 99.41 & 99.36 & 97.55 & 99.45 & 99.41 & 97.76 & 99.47 & 99.42 & 98.24 & 99.55 & 99.52 & 98.32 \\
    pipe fryum & 93.60 & 97.04 & 90.68 & 95.15 & 97.69 & 92.66 & 95.91 & 98.09 & 93.37 & 97.11 & 98.64 & 94.79 \\
    \midrule
    Mean & 93.20 & 94.13 & 89.78 & 94.75 & 95.05 & 91.28 & 95.31 & 95.43 & 92.21 & 95.95 & 95.97 & 93.01 \\
    \bottomrule
  \end{tabular}
\end{table*}

\begin{table*}[!tp]
  \caption{Per-category results on LOCO. Our AUROC and F1-max (\%) with $k\in\{1,2,4,8\}$, averaged over twelve seeds.}
  \label{tab:s-i-loco}
  \centering
  \small
  \setlength{\tabcolsep}{4pt}
  \begin{tabular}{@{}lcccccccc@{}}
    \toprule
     & \multicolumn{2}{c}{$k$ = 1} & \multicolumn{2}{c}{$k$ = 2} & \multicolumn{2}{c}{$k$ = 4} & \multicolumn{2}{c}{$k$ = 8} \\
    \cmidrule(lr){2-3} \cmidrule(lr){4-5} \cmidrule(lr){6-7} \cmidrule(lr){8-9}
    Category & AUROC & F1-max & AUROC & F1-max & AUROC & F1-max & AUROC & F1-max \\
    \midrule
    breakfast box & 78.76 & 78.93 & 86.63 & 83.49 & 90.37 & 86.74 & 92.04 & 88.16 \\
    juice bottle & 68.03 & 84.49 & 75.37 & 85.55 & 81.80 & 85.57 & 83.77 & 85.96 \\
    pushpins & 56.25 & 71.90 & 60.69 & 72.30 & 62.14 & 73.02 & 62.46 & 73.54 \\
    screw bag & 61.57 & 78.27 & 61.75 & 78.30 & 62.65 & 78.36 & 63.32 & 78.28 \\
    splicing connectors & 73.18 & 77.61 & 77.84 & 79.33 & 82.89 & 81.46 & 86.10 & 82.67 \\
    \midrule
    Mean & 67.56 & 78.24 & 72.45 & 79.79 & 75.97 & 81.03 & 77.54 & 81.72 \\
    \bottomrule
  \end{tabular}
\end{table*}

\begin{table*}[!tp]
  \caption{Per-material results on Kaputt. Our AUROC and F1-max (\%) with $k\in\{1,2,3\}$, using the fixed native references of each item and a single seed.}
  \label{tab:s-i-kaputt}
  \centering
  \small
  \setlength{\tabcolsep}{4pt}
  \begin{tabular}{@{}lcccccc@{}}
    \toprule
     & \multicolumn{2}{c}{$k$ = 1} & \multicolumn{2}{c}{$k$ = 2} & \multicolumn{2}{c}{$k$ = 3} \\
    \cmidrule(lr){2-3} \cmidrule(lr){4-5} \cmidrule(lr){6-7}
    Material & AUROC & F1-max & AUROC & F1-max & AUROC & F1-max \\
    \midrule
    book other & 62.39 & 52.94 & 69.23 & 55.17 & 65.38 & 55.56 \\
    book paper & 58.19 & 56.75 & 54.61 & 54.88 & 55.75 & 54.42 \\
    book plastic tight wrap & 57.73 & 46.51 & 49.10 & 43.86 & 55.25 & 46.15 \\
    cardboard & 54.33 & 55.84 & 53.78 & 55.45 & 54.96 & 55.09 \\
    other & 61.49 & 41.51 & 60.25 & 40.77 & 63.14 & 41.82 \\
    paper & 61.65 & 75.32 & 61.41 & 73.17 & 64.62 & 72.94 \\
    plastic bubble wrap & 63.59 & 42.65 & 54.43 & 38.81 & 47.14 & 33.17 \\
    plastic hard & 62.42 & 30.13 & 61.50 & 30.12 & 65.79 & 33.23 \\
    plastic loose bag & 56.74 & 44.98 & 54.83 & 44.53 & 57.16 & 44.35 \\
    plastic tight wrap & 57.32 & 38.51 & 58.75 & 39.81 & 59.72 & 40.77 \\
    \midrule
    Mean & 59.58 & 48.51 & 57.79 & 47.66 & 58.89 & 47.75 \\
    \bottomrule
  \end{tabular}
\end{table*}

\begin{table*}[!tp]
  \caption{Effect of the backbone. AUROC (top) and F1-max (bottom) (\%) of CompActAD at $k=4$ ($k=3$ on Kaputt) with each backbone, with its parameter count and input resolution (px). $^\dagger$Default backbone, used in all other tables. Best results are in \textbf{bold} and second best are \underline{underlined}.}
  \label{tab:s-a}
  \centering
  \small
  \setlength{\tabcolsep}{4pt}
  \begin{tabular}{@{}llcccccccc@{}}
    \toprule
    Metric & Backbone & Params & Resolution & LOCO & MVTec-AD & VisA & HeadCT & LAG & Kaputt \\
    \midrule
    \multirow{3}{*}{AUROC} & DINOv2 ViT-g/14$^\dagger$ & 1.1B & 672 & \underline{75.97} & \underline{98.69} & \underline{95.31} & \textbf{93.35} & 72.23 & \underline{58.89} \\
     & DINOv3 ViT-7B/16 & 6.7B & 448 & \textbf{77.08} & \textbf{98.86} & \textbf{95.65} & \underline{92.12} & \underline{74.50} & 58.36 \\
     & DINOv3 ViT-B/16 & 86M & 448 & 69.90 & 98.23 & 94.37 & 88.84 & \textbf{78.39} & \textbf{60.09} \\
    \midrule
    \multirow{3}{*}{F1-max} & DINOv2 ViT-g/14$^\dagger$ & 1.1B & 672 & \underline{81.03} & \underline{97.91} & \textbf{92.21} & \textbf{90.65} & 84.15 & \textbf{47.75} \\
     & DINOv3 ViT-7B/16 & 6.7B & 448 & \textbf{81.46} & \textbf{98.11} & \underline{92.03} & \underline{89.45} & \underline{84.85} & 47.15 \\
     & DINOv3 ViT-B/16 & 86M & 448 & 78.67 & 97.57 & 90.90 & 88.45 & \textbf{85.11} & \underline{47.52} \\
    \bottomrule
  \end{tabular}
\end{table*}

\begin{table*}[!tp]
  \caption{Sensitivity to the number of visual words per dataset. AUROC (\%) at $k=4$ ($k=3$ on Kaputt) for every number of visual words $K$, at $T=0.25$ and $c=1$. Best results are in \textbf{bold} and second best are \underline{underlined}.}
  \label{tab:s-g-k}
  \centering
  \small
  \setlength{\tabcolsep}{4pt}
  \begin{tabular}{@{}cccccccc@{}}
    \toprule
    $K$ & LOCO & MVTec & VisA & HeadCT & LAG & Kaputt & Avg. \\
    \midrule
    8 & \underline{76.46} & 98.23 & 95.20 & 92.71 & \textbf{72.27} & \textbf{59.07} & 82.32 \\
    16 & \textbf{76.70} & 98.61 & \textbf{95.32} & 93.06 & \underline{72.23} & \underline{59.05} & \textbf{82.50} \\
    32 & 75.97 & \textbf{98.69} & \underline{95.31} & \underline{93.35} & \underline{72.23} & 58.89 & \underline{82.41} \\
    64 & 75.39 & \underline{98.67} & 95.30 & \textbf{93.36} & 72.20 & \underline{59.05} & 82.33 \\
    \bottomrule
  \end{tabular}
\end{table*}

\begin{table*}[!tp]
  \caption{Sensitivity to the gate per dataset. AUROC (\%) at $k=4$ ($k=3$ on Kaputt) for every temperature $T$ and margin $c$, at $K=32$. Best results are in \textbf{bold} and second best are \underline{underlined}.}
  \label{tab:s-g}
  \centering
  \small
  \setlength{\tabcolsep}{4pt}
  \begin{tabular}{@{}ccccccccc@{}}
    \toprule
    $T$ & $c$ & LOCO & MVTec & VisA & HeadCT & LAG & Kaputt & Avg. \\
    \midrule
    0.125 & 0 & 80.07 & 98.68 & 94.65 & 90.15 & 72.57 & 58.73 & 82.47 \\
    0.125 & 0.5 & 76.41 & 98.71 & \underline{95.31} & 93.32 & 72.27 & 58.89 & 82.49 \\
    0.125 & 1 & 74.97 & 98.61 & 95.28 & \textbf{93.40} & 72.14 & 59.03 & 82.24 \\
    0.125 & 1.5 & 74.43 & 98.61 & 95.27 & \textbf{93.40} & 72.12 & \textbf{59.27} & 82.18 \\
    0.125 & 2 & 73.83 & 98.61 & 95.27 & \textbf{93.40} & 72.12 & 59.18 & 82.07 \\
    0.125 & 3 & 73.48 & 98.61 & 95.27 & \textbf{93.40} & 72.12 & 59.00 & 81.98 \\
    0.25 & 0 & 80.60 & 98.68 & 94.45 & 89.42 & 73.00 & 58.43 & 82.43 \\
    0.25 & 0.5 & 78.19 & 98.83 & 95.28 & 92.79 & 72.50 & 58.85 & 82.74 \\
    0.25 & 1 & 75.97 & 98.69 & \underline{95.31} & 93.35 & 72.23 & 58.89 & 82.41 \\
    0.25 & 1.5 & 74.92 & 98.62 & 95.28 & \underline{93.39} & 72.14 & \underline{59.23} & 82.26 \\
    0.25 & 2 & 74.30 & 98.61 & 95.27 & \textbf{93.40} & 72.12 & 59.20 & 82.15 \\
    0.25 & 3 & 73.57 & 98.61 & 95.27 & \textbf{93.40} & 72.12 & 59.00 & 82.00 \\
    0.5 & 0 & \textbf{80.77} & 98.63 & 94.22 & 88.57 & 73.28 & 58.24 & 82.29 \\
    0.5 & 0.5 & 79.87 & \underline{98.85} & 95.01 & 91.35 & 73.02 & 58.56 & 82.77 \\
    0.5 & 1 & 78.34 & \underline{98.85} & 95.29 & 92.72 & 72.67 & 58.82 & 82.78 \\
    0.5 & 1.5 & 76.82 & 98.76 & \textbf{95.33} & 93.20 & 72.39 & 58.96 & 82.58 \\
    0.5 & 2 & 75.66 & 98.68 & \underline{95.31} & 93.35 & 72.24 & 59.08 & 82.38 \\
    0.5 & 3 & 74.33 & 98.62 & 95.27 & \textbf{93.40} & 72.14 & 59.08 & 82.14 \\
    1 & 0 & \underline{80.74} & 98.57 & 94.06 & 87.98 & \textbf{73.46} & 57.65 & 82.08 \\
    1 & 0.5 & 80.52 & 98.74 & 94.58 & 89.63 & \underline{73.41} & 58.21 & 82.51 \\
    1 & 1 & 80.00 & 98.84 & 94.95 & 91.09 & 73.27 & 58.57 & 82.79 \\
    1 & 1.5 & 79.28 & \textbf{98.87} & 95.18 & 92.04 & 73.06 & 58.97 & \textbf{82.90} \\
    1 & 2 & 78.44 & \underline{98.85} & 95.29 & 92.62 & 72.83 & 58.86 & \underline{82.82} \\
    1 & 3 & 76.76 & 98.76 & \textbf{95.33} & 93.16 & 72.47 & 58.88 & 82.56 \\
    \bottomrule
  \end{tabular}
\end{table*}

\begin{table*}[!tp]
  \caption{Runtime of CompActAD with DINOv2 ViT-g, all reference views rotated, at batch 1 on one NVIDIA RTX 5000 Ada (PyTorch 2.13.0, CUDA 12.6, bf16 autocast forward): the median time per image of each step over 100 MVTec-AD test images, the reference set built once per shot draw (median over twelve draws), and peak GPU memory over the whole run, including the reference set, for each number of shots $k$. At $k=1$, the composition score and the gate are not used.}
  \label{tab:s-f}
  \centering
  \small
  \setlength{\tabcolsep}{4pt}
  \begin{tabular}{@{}lcccc@{}}
    \toprule
    Step (ms per image) & $k{=}1$ & $k{=}2$ & $k{=}4$ & $k{=}8$ \\
    \midrule
    Load and preprocess & 36.9 & 36.2 & 37.0 & 37.1 \\
    Token extraction & 73.4 & 73.3 & 73.1 & 73.7 \\
    Appearance score & 18.0 & 35.8 & 81.4 & 169.5 \\
    Composition score & --- & 0.7 & 0.9 & 1.1 \\
    Reference-calibrated scores and gate & --- & 0.4 & 0.4 & 0.4 \\
    \midrule
    Total per image & 128.9 & 147.4 & 193.0 & 280.8 \\
    Reference set, built once (s) & 0.91 & 3.31 & 9.13 & 28.46 \\
    Peak GPU memory (GiB) & 9.9 & 10.8 & 13.6 & 19.5 \\
    \bottomrule
  \end{tabular}
\end{table*}

\clearpage

  % ARXIV VERSION

\end{document}